\documentclass{article}

\IfFileExists{arxiv.sty}{%
  \PassOptionsToPackage{numbers,sort&compress}{natbib}%
  \usepackage{arxiv}%
}{%
  \PassOptionsToPackage{expansion=false}{microtype}%
  \usepackage[margin=1in]{geometry}%
  \usepackage[numbers,sort&compress]{natbib}%
}

\usepackage[utf8]{inputenc} % allow utf-8 input
\usepackage[T1]{fontenc}    % use 8-bit T1 fonts
\usepackage{hyperref}       % hyperlinks
\usepackage{url}            % simple URL typesetting
\usepackage{booktabs}       % professional-quality tables
\usepackage{amsfonts}       % blackboard math symbols
\usepackage{nicefrac}       % compact symbols for 1/2, etc.
\usepackage{microtype}      % microtypography
\usepackage{amsmath}
\usepackage{tabularx}
\usepackage{array}
\usepackage{graphicx}
\graphicspath{ {./images/} }

\title{ThreadAtlas: A Provenance-Preserving Knowledge Graph Framework for Retrieval-Augmented Generation}

\author{
 Justin Hoffman \\
  School of Information Technology\\
  Illinois State University\\
  Normal, IL 61761 \\
  \texttt{jrhoff2@ilstu.edu} \\
   \And
 Xing Fang \\
  School of Information Technology\\
  Illinois State University\\
  Normal, IL 61761 \\
  \texttt{xfang13@ilstu.edu} \\
}

\date{}

\begin{document}
\maketitle
\begin{abstract}
Language-model-constructed knowledge graphs increasingly power retrieval-augmented generation (RAG), yet fact extraction, entity merging, and summarization frequently sever claims from their supporting evidence, obstructing model and human verification. We present ThreadAtlas, a provenance-preserving graph architecture where individual documents retain ownership of their entities, narratives, and verbatim facts, with every quotation programmatically anchored in the source text. Claim-free parent nodes link coreferent entities across documents without detaching assertions from their origin. Retrieval fuses dense and keyword search across graph records and raw text, expanding via identity and structural links to pack records with their source passages into the reader context. Rendering the store as a wiki further allows users to audit any entity or claim directly against its source. At a 2,000-token budget on LongMemEval, ThreadAtlas outperforms standard RAG by 3.8 points on isolated histories and by 11.6 points (45.2\% vs. 33.6\%) across 24,071 pooled documents---exceeding standard RAG even at six times the context budget, while hybrid text search gives no gain and multi-hop traversal adds 0.2 points. Under public OmniMemEval and GraphRAG-Bench protocols, ThreadAtlas scores 88.90\% (LoCoMo), 87.00\% (LongMemEval), 64.34 (Novel), and 74.37 (Medical), demonstrating that RAG graph efficacy stems primarily from auditable evidence representation rather than traversal depth.
\end{abstract}

\section{Introduction}
\label{sec:introduction}

Retrieval-augmented generation (RAG) grounds language model responses in text retrieved from a corpus~\cite{lewis2020rag}. When answers require synthesizing information across many documents, graph-based RAG systems construct entity graphs, community summaries, or summary trees and retrieve over these derived structures~\cite{edge2024graphrag,guo2024lightrag,jimenezgutierrez2024hipporag,sarthi2024raptor}. Similarly, agent-memory systems construct temporal knowledge graphs from conversational histories~\cite{rasmussen2025zep}. In these representations, the retrieved unit is typically a model-generated artifact, such as an extracted triple, a merged entity description, or a community summary. When mentions across different documents are resolved to a single node, their associated statements are pooled together. Consequently, neither a human reader nor a downstream model can determine which source asserted a given claim, rendering extraction or entity-merging errors indistinguishable from verified evidence. Trustworthy retrieval requires that every claim remain inspectable against its original source passage, by both models and humans, even after cross-document identities are resolved. While provenance tracking, entity resolution, and quotation grounding each have established precedents (Section~\ref{sec:related-work}), existing graph-RAG designs fail to separate entity identity from claim ownership. Recognizing that two mentions refer to the same entity should link their evidence without transferring assertions between documents.

ThreadAtlas is built on that separation. A model proposes and code verifies against the source. Each document owns its entities. For each entity it holds a narrative that follows the entity unit by unit through the text, quoted facts about it, and summaries written from both. A parent node joins instances judged to share an identity and holds no claims. Retrieval searches graph records and source text together and returns every fact with its passage, and a wiki renders the same store for people. For example, across the Oz novels, a claim-free parent node for Ozma links Tip in The Marvelous Land of Oz with Ozma in Ozma of Oz. The assertion that Tip is Princess Ozma remains strictly owned by the earlier book and linked to the exact passage where Mombi reveals the boy's identity, while the later book retains its own independent claims.

Searched as one store of 24,071 documents, the graph improves LongMemEval accuracy over plain RAG by 11.6 points, about three times its gain when each question searches only its own history. An ablation attributes the gain to the graph's records, not to hybrid search or graph traversal.

The contributions are:

\begin{enumerate}
\item \textbf{Provenance-preserving knowledge representation.} A document-centric graph that tracks each entity's narrative through its source text alongside evidence-linked claims, keeping both within their source documents while resolving entity identity across documents.

\item \textbf{Evidence-grounded retrieval.} A retrieval method that builds RAG context from graph records, source passages and graph links, plus a wiki in which a person can audit every claim against its source.

\item \textbf{Empirical evaluation.} An ablation of retrieval and graph components over a large mixed store, results under the public protocols of OmniMemEval and GraphRAG-Bench, and a measured construction cost.
\end{enumerate}

\section{Related Work}
\label{sec:related-work}

\subsection{Knowledge-Graph-Based Retrieval-Augmented Generation}
\label{sec:graph-rag}

GraphRAG extracts entities and relationships from text chunks, merges same-named entities into one summarized description, clusters the graph into communities and answers global questions from community summaries~\cite{edge2024graphrag}. LightRAG indexes entity and relation descriptions for dual-level keyword retrieval and deduplicates entities across chunks~\cite{guo2024lightrag}. HippoRAG and HippoRAG 2 link phrase nodes to passages and rank passages by personalized PageRank~\cite{jimenezgutierrez2024hipporag,jimenezgutierrez2025memory}. RAPTOR builds a tree of recursive summaries over chunks~\cite{sarthi2024raptor}. Although prior systems link graph elements to source chunks, their retrieved unit remains a merged entity description, blending assertions from distinct sources prior to retrieval. By contrast, ThreadAtlas retrieves document-local records, each anchored to its own source, and uses identity links only to bring related instances into the context.

\subsection{Knowledge Graph Construction, Entity Resolution and Provenance}
\label{sec:kg-provenance}

Document-level information extraction identifies salient entities and their relations across a document~\cite{jain2020scirex}. Entity linking resolves mentions to shared identities~\cite{wu2020entitylinking}, and linked-data practice distinguishes co-reference bundles from merging identifiers, so each source's statements stay attributable~\cite{glaser2009coreference}. Provenance models attach source and derivation to individual assertions~\cite{lebo2013provo,groth2010nanopublication}. LangExtract grounds each extraction in source character offsets~\cite{goel2026langextract}, and CoSER builds per-character accounts by segment~\cite{wang2025coser}. None of these mechanisms is new on its own. ThreadAtlas combines them so that identity links never move a claim from its source document and every retrieved fact arrives with its located passage.

\subsection{Long-Term Memory and Evidence Attribution}
\label{sec:memory-attribution}

Zep builds a temporal knowledge graph from conversation episodes, resolving entities and invalidating superseded facts~\cite{rasmussen2025zep}. Mem0 extracts memories and adds, updates or deletes them as conversations proceed~\cite{chhikara2025mem0}. Both resolve conflicts at write time; ThreadAtlas keeps conflicting records, each dated and attributed, and tells the reader that the later one is current. LongMemEval~\cite{wu2025longmemeval} and LoCoMo~\cite{maharana2024locomo} evaluate such memory over long chat histories. Citation-backed generation~\cite{gao2023citations} and post-hoc attribution~\cite{gao2023rarr} tie generated statements to evidence, and sensemaking tools let analysts navigate entities across documents~\cite{stasko2008jigsaw}. ThreadAtlas applies attribution at graph construction, ensuring that every claim is inherently bound to its source before either a model or a human inspects it.

\section{The ThreadAtlas Framework}
\label{sec:framework}

\begin{figure}[!htbp]
  \centering
  \includegraphics[width=\linewidth,height=0.75\textheight,keepaspectratio]{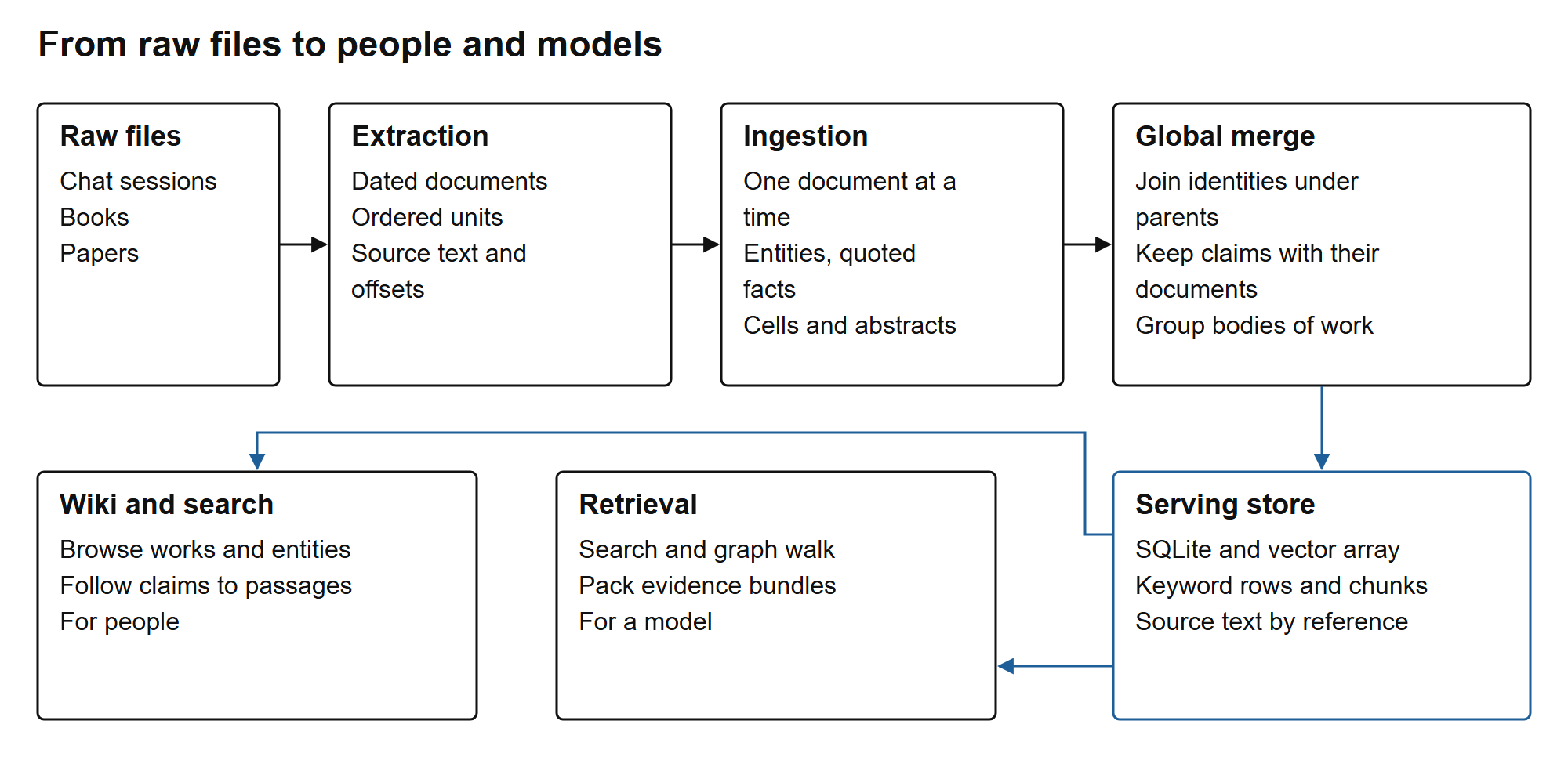}
  \caption{ThreadAtlas builds one serving store through extraction, ingestion and global merge; the wiki serves people and retrieval serves a model.}
  \label{fig:figure1}
\end{figure}

ThreadAtlas is built in three phases (Figure~\ref{fig:figure1}). Extraction converts each raw file into a dated document of ordered units. Ingestion reads one document at a time and produces entities, quoted facts, narrative cells and abstracts, all owned by that document. Global merge links identities across documents and writes one serving store with keyword and vector indexes. Retrieval and the wiki both read that store. Two language models of one family build the graph: the smaller makes most calls and the larger judges and consolidates.

\subsection{Knowledge Representation and Provenance Preservation}
\label{sec:representation}

A document \(D\) comprises raw text \(T_{D}\) partitioned into an ordered sequence of structural units \(\left( u_{1},\ldots,u_{n} \right)\), such as chapters, sections, or dialogue turns. Each unit \(u_{i} \subseteq T_{D}\) corresponds to a contiguous text span and carries an associated timestamp when provided by the source. Each document \(D\) owns a set of local entities \(E_{D}\). Within \(D\), an extracted claim is defined as a tuple

\[c = (s,r,o,q,u,[a,b)),\quad s \in E_D,\quad u \subseteq T_D,\quad T_D[a:b] = q,\]

consisting of a subject \(s\), relation \(r\), and object \(o\), grounded in a verbatim quotation \(q\) located at character offsets \(\lbrack a,b)\) within unit \(u\). Alongside discrete claims, a \emph{narrative cell} provides a model-generated account of a single entity within a single unit \(u\), while an \emph{abstract} summarizes either an entity across the entire document or the document itself. Ordered sequentially by unit, an entity's narrative cells trace its progression throughout \(D\).

\begin{figure}[!htbp]
  \centering
  \includegraphics[width=0.81\linewidth,height=0.75\textheight,keepaspectratio]{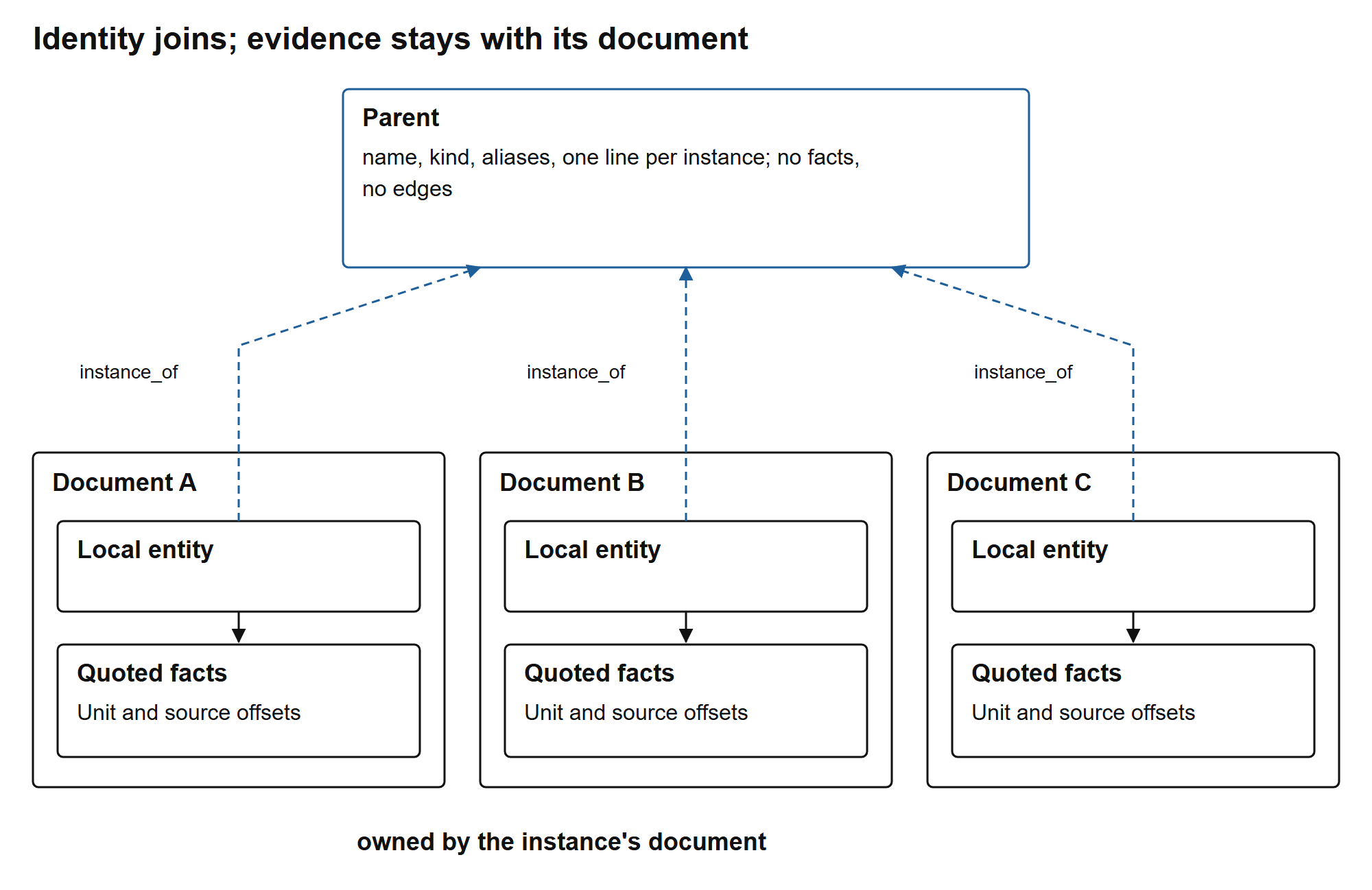}
  \caption{Each document owns its entities and quoted facts; a parent joins instances of one identity and holds no claim.}
  \label{fig:figure2}
\end{figure}

A human auditor thus examines an entity's contextual progression rather than isolated facts. Across the corpus, a parent node $P$ links coreferent instances $I(P)$, storing a canonical name from one instance, known aliases, and a one-line pointer per instance. Because P stores no claims, linking never alters claim ownership: Tip in The Marvelous Land of Oz and Ozma in Ozma of Oz share a parent node while each book retains its own assertions (Figure~\ref{fig:figure2}), and conflicting sources persist as separate, dated records.

Offsets index the stored extracted text \(T_{D}\) rather than raw file bytes, establishing \(T_{D}\) as the sole canonical reference for resolving all units, quotations, and chunks; store initialization re-slices every quotation against \(T_{D}\) and aborts on any mismatch.

While an erroneous identity link leaves local document records intact, it can introduce an unrelated instance's abstracts into the retrieval context (Section~\ref{sec:retrieval}). Provenance preservation does not prevent linking errors, but it keeps them visible and attributable to their source documents.

\subsection{Evidence Verification}
\label{sec:verification}

Three distinct properties are checked by three different processes.

\textbf{Source-location integrity:} is the quotation present? The model never supplies offsets. Code locates each quotation in its unit by exact match. Failing that, it matches after normalizing spacing and hyphens, after removing the model's quotation marks, or by its words in order. It then stores the source's own slice. Of 1,238,094 proposed quotations, 1,215,850 (98.2\%) were located; the rest were refused.

\textbf{Claim-evidence consistency:} does the quotation support the claim? A verbatim quotation can still fail to support what is attributed to it. A model checks support; a flagged fact gets a second look that keeps, rewords within its quotation or drops it, and survivors are checked again. These checks dropped 63,192 located facts (5.2\%). A call the model refuses does not drop a fact.

\textbf{Human verifiability:} can a person judge the claim? The wiki puts every claim one click from its passage, shown inside its full unit, where pronouns and qualifications can be resolved (Section~\ref{sec:inspection}).

\subsection{Construction}
\label{sec:construction}

\textbf{Document extraction.} ThreadAtlas reads PDF, plain text and JSON chat histories. A chat becomes one unit per turn without a model call. A book or paper is read whole as numbered lines. The model returns its metadata, regions and section boundaries, citing each boundary by line number and first words, and code accepts a boundary only where those words occur. Works are dated by composition, from the page or a web search. Sections are grouped into units that never cross a change of date or kind, so front matter, notes and licenses stay apart from the body. The corpus yields 24,071 documents and 251,421 units.

\textbf{Entity and claim extraction.} Each unit of a book or paper is read independently in three calls. The first returns entities with their kind, surface forms and salience. The second returns candidate facts, each with a quotation. The third returns a unit summary with a narrative cell per major entity. An entity is kept only if a surface form occurs in the unit. A fact is kept only if its subject is a kept entity and its quotation is located (Section~\ref{sec:verification}).

\textbf{Document-local reconciliation.} Entities from different units of one document that share a proper name and kind are joined directly. Other pairs that share a surface form, a name word or an is-a link are judged by the larger model. Reconciling within a document before linking across documents gives the cross-document judge one consolidated instance per document, with its abstract and cast.

\textbf{Evidence-linked representation.} Unit summaries are folded into a document abstract and each major entity's facts and cells into an entity abstract. A major entity with four or more facts is adjudicated by the larger model, which records contradictions and keeps both facts. Salience is a pragmatic filter: an entity is major if it would appear in a two-sentence summary of its unit, and only major entities receive nodes, cells and abstracts. Of 97,754 entities in the books and papers, 28,398 are major. Facts about minor entities are stored as inverses when they point at a major entity; 17,688 facts (1.5\% of located facts) touched no major entity and were not stored. Their passages remain searchable through the raw-text chunks.

Chat sessions follow a shorter path suited to personal memory (Table~\ref{tab:table1}). The example claim from The Marvelous Land of Oz is (Tip, is\_identical\_to, Princess Ozma), qualified ``in transformed form''. Its quotation, ``that is the Princess Ozma---the child brought to me by the Wizard \ldots{} and she pointed her long bony finger straight at the boy'', lies at characters 229,745 to 229,950 of the book's text.

\begin{table}[htbp]
  \caption{Construction for books and papers compared with chat sessions.}
  \label{tab:table1}
  \centering
  \small
  \setlength{\tabcolsep}{4pt}
  \renewcommand{\arraystretch}{1.12}
  \begin{tabularx}{\linewidth}{@{}p{0.20\linewidth}XX@{}}
    \toprule
    \textbf{Operation} & \textbf{Books and papers} & \textbf{Chat sessions} \\
    \midrule
    Segmentation & sections grouped into units & one unit per turn \\
    Entity extraction & per unit & per stretch of turns \\
    Salience & importance within a unit & usefulness in a later conversation \\
    Evidence & quotations located in units & quotations located in turns \\
    Representation & facts, cells, entity and document abstracts & facts and a session abstract \\
    \bottomrule
  \end{tabularx}
\end{table}

\textbf{Cross-document entity linking.} Documents are processed in date order in ten arrivals that interleave every source, simulating a collection that grows over time. Each local entity is offered up to five candidate parents: those sharing its name, then those whose vectors are within cosine 0.80. A judge model sees the two entities' texts, their casts and up to five instances already under the candidate parent, but no similarity score, and rules same or different. An entity that matches no parent founds one; parents formed in parallel are reconciled after each arrival. Parent summaries are rewritten for people and never read by the judge, so rewriting cannot change what is joined. The store holds 131,345 parents, of which 29,165 join two or more instances. Against a key built from Wikipedia's list of Oz characters, linking across the 26 Oz books outside development joined 1,276 of 1,347 same-identity pairs (recall 0.947) with one wrong join. Grouping the 189 books and papers into bodies of work reaches a harmonic purity of 0.981 against their source collections.

\textbf{Storage.} The store is one SQLite file with an FTS5 keyword index ranked by BM25~\cite{robertson2009bm25} and one vector array from bge-small-en-v1.5~\cite{xiao2024cpack}, run locally. Each document's text is also cut into 256-token chunks with a 32-token overlap, so search reaches raw text that no fact was extracted from. Each fact is linked to every chunk that holds its whole quotation.

\section{Evidence-Grounded Retrieval and Human Inspection}
\label{sec:retrieval-inspection}

\subsection{Retrieval}
\label{sec:retrieval}

\begin{figure}[!htbp]
  \centering
  \includegraphics[width=\linewidth,height=0.75\textheight,keepaspectratio]{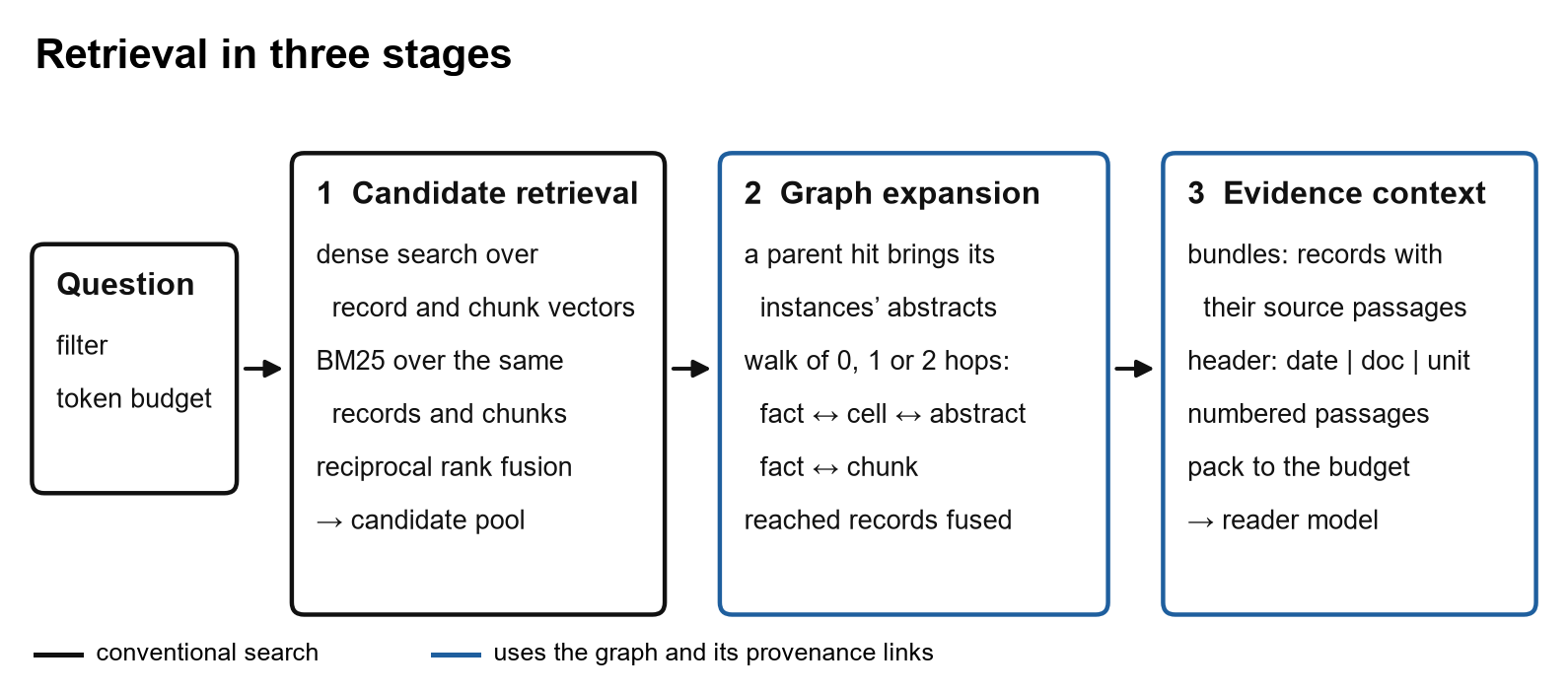}
  \caption{Retrieval: candidate retrieval uses conventional search; graph expansion and evidence construction use the graph and its provenance links.}
  \label{fig:figure3}
\end{figure}

Retrieval takes a question, an optional document filter and a token budget, and proceeds in three stages (Figure~\ref{fig:figure3}).

\textbf{Stage 1, candidate retrieval.} The question is scored against every vector in the store, a record taking the score of its best vector, and against the keyword index by BM25. The top 40 of each list are fused by reciprocal rank~\cite{cormack2009rrf}:

\[\operatorname{score}(r)=\sum_L \frac{1}{60+\operatorname{rank}_L(r)}.\]

Facts, cells, abstracts and chunks enter one candidate pool at their fused score.

\textbf{Stage 2, graph expansion.} A parent that is hit does not enter as evidence; it brings in the ten abstracts of its instances closest to the question. With one or two hops, a walk starts from the 20 best records and follows the graph's links. A fact links to its cell, abstract and containing chunks. A cell links to its abstract, facts and neighboring cells. Any record links to the abstracts of its parent's other instances. Along each link it takes the ten records closest to the question, discounted by 0.8 per hop, and the records reached are fused as a third ranked list. At zero hops the pool still contains graph records and parent expansion; only the walk is removed.

\begin{figure}[!htbp]
  \centering
  \includegraphics[width=0.75\linewidth,height=0.75\textheight,keepaspectratio]{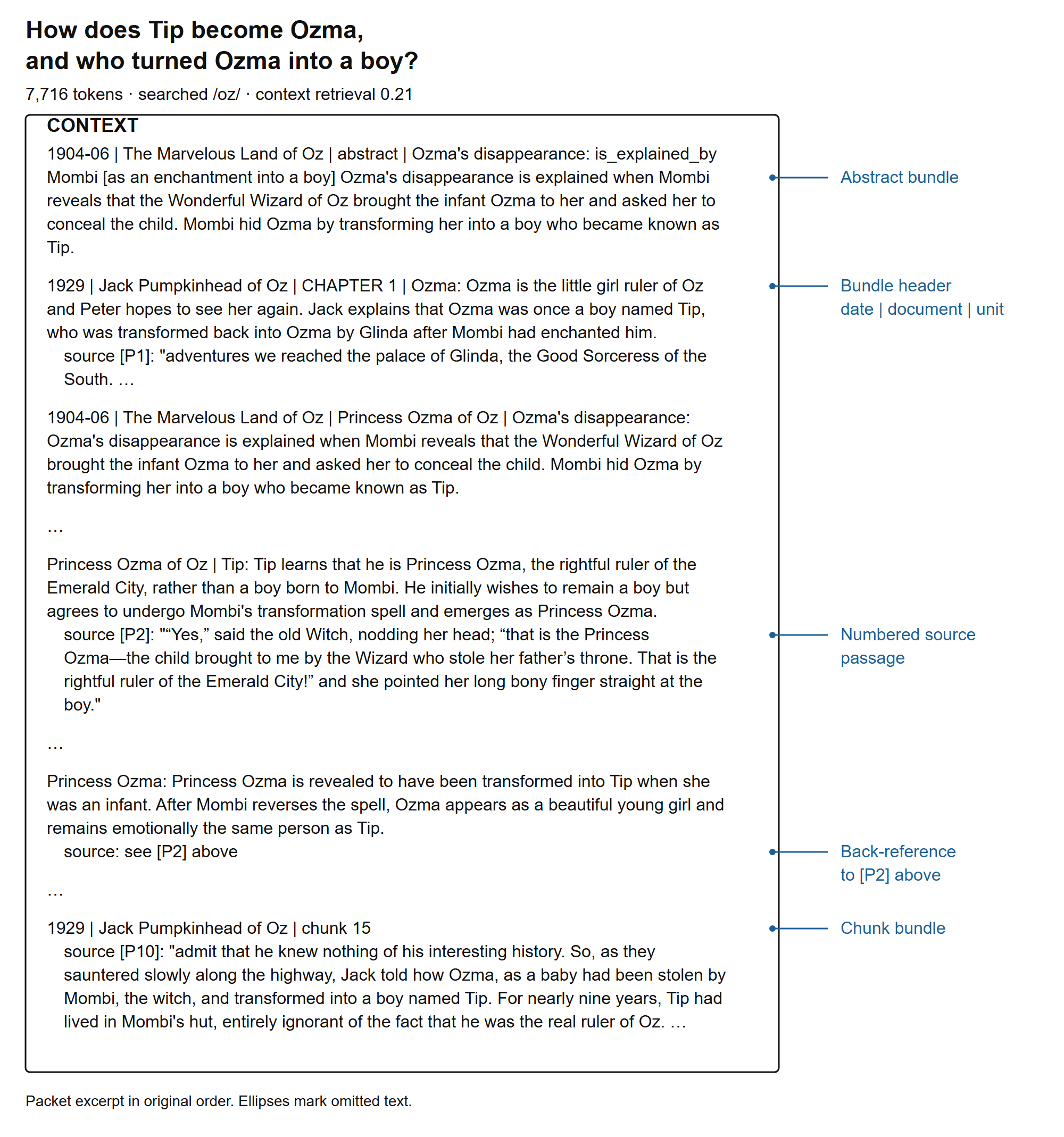}
  \caption{Part of a retrieved context: each graph record is headed by its date, document and unit and followed by its numbered source passage. The 1929 cell credits Glinda with turning Tip back into Ozma. Its full passage {[}P1{]}, cut here, says Glinda forced Mombi to disenchant Tip, and {[}P2{]} shows Mombi naming the boy as Ozma.}
  \label{fig:figure4}
\end{figure}

\textbf{Stage 3, evidence context.} Records are grouped into bundles: a cell with its entity's facts in that unit, an abstract, a chunk, or facts sharing one passage. Each fact brings its passage, the whole turn for a chat and the surrounding paragraph for a book, trimmed to about 250 characters either side of the quotation. Bundles are ranked by their best record and packed to the budget. Each is headed by date, document and unit, with passages numbered so a later bundle can refer back (Figure~\ref{fig:figure4}). The reader is told that when records disagree, the later one is current.

\subsection{Human Inspection}
\label{sec:inspection}

The wiki renders the store deterministically, without model calls, and marks every model-written passage. It covers the 189 books and papers with 21,195 entity pages and 97,458 quoted facts, and offers the same keyword and semantic search~\cite{hoffman2026wiki}. The wiki supports claim inspection through a four-step process. On the Ozma page, the reader finds Tip in a section headed ``Tip in The Marvelous Land of Oz'', separate from ``Ozma in Ozma of Oz''. The claim that Tip is Princess Ozma names its document and chapter. One click opens the chapter with the quotation highlighted, where the surrounding dialogue shows who ``the boy'' is. The section for Ozma of Oz shows that book's own claims, each with its own passage, so the identity link connects the evidence without merging it.

\section{Experimental Evaluation}
\label{sec:evaluation}

\subsection{Research Questions and Data}
\label{sec:research-questions}

RQ1: Does the graph representation improve retrieval over non-graph baselines in a large mixed store? RQ2: Which components produce the effect: hybrid search, graph records or graph traversal? RQ3: How does the system perform under public benchmark protocols? RQ4: What does construction cost?

The corpus has 24,071 documents. LongMemEval's 500-question set~\cite{wu2025longmemeval} contributes 500 chat histories (23,882 sessions). GraphRAG-Bench~\cite{xiang2026graphragbench} contributes 20 novels and a medical corpus. To exercise identity and conflict, the corpus adds four collections. Its 29 Oz books reveal Tip to be Ozma. Its 9 Sherlock Holmes books contain contradictions their author never reconciled. Its 31 Greek and Roman works give many names to one entity. Its 100 CC-BY research papers cover knowledge graphs and retrieval. The medical corpus has its own store.

\subsection{Ablation}
\label{sec:ablation}

Each question is searched in two settings: whole store, against all 24,071 documents, and per source, against its own history or novel. Five arms are compared at budgets of 2,000 and 12,000 tokens. Plain RAG is vector search over raw turns on LongMemEval and over 256-token chunks on Novel. Hybrid chunks sends the store's chunks through the fused search of Stage 1, with no graph records. The other three arms are the full graph at zero, one and two hops. The reader is gpt-4o-mini-2024-07-18 at temperature 0. LongMemEval is judged by gpt-4o-2024-08-06 and compared with plain RAG per question by McNemar's test; Novel is scored by the benchmark's evaluator as the mean answer correctness of its four question types. All results are published~\cite{hoffman2026results}.

\begin{table}[htbp]
  \caption{Ablation. LongMemEval: accuracy (\%), 500 questions. Novel: GraphRAG-Bench score, 1,954 questions whole store and 1,968 per source. --: not run.}
  \label{tab:table2}
  \centering
  \small
  \setlength{\tabcolsep}{4pt}
  \renewcommand{\arraystretch}{1.12}
  \begin{tabularx}{\linewidth}{@{}>{\raggedright\arraybackslash}Xrccccc@{}}
    \toprule
    \textbf{Benchmark, setting} & \textbf{Budget} & \textbf{\shortstack{Plain\\RAG}} & \textbf{\shortstack{Hybrid\\chunks}} & \textbf{\shortstack{Graph,\\0 hops}} & \textbf{1 hop} & \textbf{2 hops} \\
    \midrule
    LongMemEval, whole store & 2,000 & 33.6 & 31.8 & 45.2 & -- & 45.4 \\
    LongMemEval, whole store & 12,000 & 41.2 & 44.0 & 47.0 & 49.0 & 50.0 \\
    LongMemEval, per source & 2,000 & 70.4 & 61.6 & 74.2 & 73.2 & 73.6 \\
    LongMemEval, per source & 12,000 & 72.4 & 68.6 & 74.0 & 76.2 & 75.2 \\
    Novel, whole store & 2,000 & 58.77 & 58.32 & 60.51 & -- & 60.61 \\
    Novel, whole store & 12,000 & 63.91 & 63.54 & 63.37 & 63.58 & 62.55 \\
    Novel, per source & 2,000 & 60.70 & 63.04 & 62.47 & 63.14 & 62.65 \\
    Novel, per source & 12,000 & 64.29 & 64.39 & 63.47 & 63.71 & 64.09 \\
    \bottomrule
  \end{tabularx}
\end{table}

The graph's advantage is largest when retrieval must search the whole mixed store (RQ1, RQ2). At 2,000 tokens the zero-hop graph exceeds plain RAG by 3.8 points per source and by 11.6 points in the whole store. There it also beats plain RAG at 12,000 tokens, 45.2 against 41.2. With two hops the graph exceeds plain RAG on LongMemEval by 11.8 points at 2,000 tokens (98 questions won, 39 lost, $p < 0.001$) and 8.8 points at 12,000 ($p = 0.0002$). Hybrid search over the same chunks shows no significant change (31.8 and 44.0; $p = 0.43$ and 0.24). At zero hops the graph already reaches 45.2 of its 45.4, so the records the graph adds to the pool, not the walk, account for the gain. The walk helps more when the budget has room: two hops add 3.0 points at 12,000 tokens (47.0 to 50.0) against 0.2 at 2,000. On Novel the graph exceeds plain RAG by a mean of 1.61 per question on the 1,954 questions every arm scored at 2,000 tokens (about 2.3 standard errors). Table~\ref{tab:table2}'s difference of 1.84 is instead the change in the mean of the four question types. At 12,000 tokens all arms lie within 1.4 points.

The graph degrades less as the store grows. Moving from per-source search to the whole store, plain RAG loses 36.8 and 31.2 points on LongMemEval and the best graph arm 28.8 and 26.2. Searching per source, the graph exceeds plain RAG on LongMemEval by 3.8 points at 2,000 tokens ($p = 0.07$) and 3.8 at 12,000 (one hop, $p = 0.045$). On Novel the gain at 2,000 tokens comes from hybrid search (63.04 against 60.70). Full context, at 115,123 tokens per question, scores 60.6 on LongMemEval, below every 2,000-token arm searched per source. The zero-hop graph scores 74.2 with 1,973 tokens, 13.6 points higher with about one fifty-eighth of the context.

\subsection{Submitted Benchmark Results}
\label{sec:benchmark-results}

ThreadAtlas was submitted to two public evaluations (RQ3). On OmniMemEval~\cite{memtensor2026omnimemeval}, the harness at commit 5e8cdc1 ran five benchmarks with its baseline models. Its memory model, gpt-4.1-mini-2025-04-14, read fresh sessions with no prebuilt store, and the harness used its shared reader and judge~\cite{hoffman2026adapter}. BEAM, PersonaMem v2 and HaluMem are run as packaged by the harness. On GraphRAG-Bench, each subset was built into its own store with bge-large-en-v1.5 vectors~\cite{xiao2024cpack}. Each question searched its own source and was answered by gpt-4o-mini-2024-07-18 at temperature 0. Answers were scored by the benchmark's evaluator at commit fdbab59.

\begin{table}[htbp]
  \caption{Submitted results. OmniMemEval scores are judged accuracy (\%) except BEAM (nugget score) and PersonaMem v2 (rule matching); context tokens are the mean sent to the reader. GraphRAG-Bench scores are the mean answer correctness of four question types, with the system's place on the public leaderboard as of December 7, 2026.}
  \label{tab:table3}
  \centering
  \small
  \setlength{\tabcolsep}{4pt}
  \renewcommand{\arraystretch}{1.12}
  \begin{tabularx}{\linewidth}{@{}l>{\raggedright\arraybackslash}Xrrr@{}}
    \toprule
    \textbf{Evaluation} & \textbf{Benchmark} & \textbf{Questions} & \textbf{Score} & \textbf{\shortstack{Context\\tokens}} \\
    \midrule
    OmniMemEval & LoCoMo & 1,540 & 88.90 & 6,213 \\
    OmniMemEval & LongMemEval & 500 & 87.00 & 4,351 \\
    OmniMemEval & BEAM 100K & 400 & 73.12 & 5,664 \\
    OmniMemEval & PersonaMem v2 & 5,000 & 36.92 & 4,268 \\
    OmniMemEval & HaluMem-Medium & 3,467 & 83.82 & 3,052 \\
    GraphRAG-Bench & Novel & 2,007 & 64.34 (5th of 23) & -- \\
    GraphRAG-Bench & Medical & 2,059 & 74.37 (7th of 23) & -- \\
    \bottomrule
  \end{tabularx}
\end{table}

By question type, GraphRAG-Bench Novel scores 67.00 on fact retrieval, 59.06 on complex reasoning, 69.37 on contextual summarization and 61.93 on creative generation; Medical scores 74.13, 76.81, 77.11 and 69.42. Both results are listed on the GraphRAG-Bench public leaderboard, fifth of 23 systems on Novel and seventh of 23 on Medical as of December 7, 2026.

\subsection{Construction Cost}
\label{sec:cost}

Every model call is logged with its step, model, tokens and cost. Over 68,250,400 source tokens (o200k\_base), the build used 611,890 calls and 849,983,681 model tokens, 12.5 per source token, for \$429.53 (Table~\ref{tab:table4}; RQ4). Extraction tokens come from a logged re-run. The extraction actually used ran on a model about twice the price, which makes the build as run \$431.81.

\begin{table}[htbp]
  \caption{Construction cost by phase. Multiplier: model tokens read and written per source token.}
  \label{tab:table4}
  \centering
  \small
  \setlength{\tabcolsep}{4pt}
  \renewcommand{\arraystretch}{1.12}
  \begin{tabularx}{\linewidth}{@{}Xrrrr@{}}
    \toprule
    \textbf{Phase} & \textbf{Calls} & \textbf{Model tokens} & \textbf{Multiplier} & \textbf{Cost} \\
    \midrule
    Extraction & 1,434 & 31,037,284 & 0.45 & \$5.96 \\
    Ingestion & 160,961 & 482,417,490 & 7.07 & \$315.18 \\
    Global merge & 449,495 & 336,528,907 & 4.93 & \$108.39 \\
    \textbf{Total} & \textbf{611,890} & \textbf{849,983,681} & \textbf{12.5} & \textbf{\$429.53} \\
    \bottomrule
  \end{tabularx}
\end{table}

Chat sessions are 83.6\% of the source text but 38\% of ingestion cost, at \$2.11 per million source tokens. Books and papers cost \$17.42, because each unit is read three times and then reconciled, folded and adjudicated by the larger model, which accounts for 90.3\% of their ingestion cost. The finished store runs on one machine as one SQLite file, one vector array and a local embedding model.

\section{Discussion and Limitations}
\label{sec:discussion}

The ablation separates three effects that graph-RAG evaluations usually combine. Hybrid search alone did not help in the whole store, and graph traversal added little beyond the records already in the pool. What helped was the representation: dated, document-attributed facts, cells and abstracts that compete with raw text for the same budget, and parent links that bring related instances into view. The effect is largest where retrieval is hardest, a large store mixing many sources.

\textbf{Extraction and provenance reliability.} Location checks establish that a quotation exists, not that the claim is correct; support checks, summaries and identity links are model judgements. Errors propagate: an extraction error yields a wrong fact, and a wrong identity link can place an unrelated abstract in the context even when every quotation is correctly located.

\textbf{Generalizability and validity.} Identity was scored on one answer key, the chat histories are synthetic, all text is English, and books and papers are few relative to chat sessions. One model family built the graph.

\textbf{Scale and usability.} Arrivals over time were simulated in one build of 24,071 documents; incremental update and deletion are not implemented.

Future work follows from these limits. The graph must be maintained under document insertion, change and deletion while keeping provenance and identity. Extraction and linking accuracy should be measured, and confidence shown with the evidence. A user study could test whether source-linked navigation improves verification accuracy and trust calibration.

\section{Conclusion}
\label{sec:conclusion}

ThreadAtlas is a provenance-preserving knowledge graph framework for RAG. Documents own their entities, narratives and claims, every extracted fact carries a located quotation. Cross-document identity links connect evidence without moving it.

The graph's advantage grows with the store. At 2,000 tokens it beats plain RAG on LongMemEval by 3.8 points per source and by 11.6 points across all 24,071 documents. Hybrid search over the same text gives no gain, and traversal adds almost nothing. The same system scores 88.90\% on LoCoMo and 87.00\% on LongMemEval under OmniMemEval, and 64.34 and 74.37 on GraphRAG-Bench Novel and Medical.

The value of knowledge graphs in RAG lies not only in traversing relationships. It also lies in how information is represented, connected and grounded in its original evidence. ThreadAtlas keeps every claim traceable to its source, for the answering model and for the person auditing the graph.

\section*{Artifact Availability}

The repository~\cite{hoffman2026pipeline} holds the pipeline notebooks, the OmniMemEval adapter and run records, and links to the extraction data, ingestion packages and store as public datasets. The wiki~\cite{hoffman2026wiki} and every ablation result~\cite{hoffman2026results} are public. Quoted source material keeps its own license; LoCoMo's terms are noncommercial.

\section*{Use of Generative AI}

During the preparation of this manuscript, the author used Claude (Anthropic) and ChatGPT and Codex (OpenAI) to propose, audit, and revise text, check reported figures against the results, and produce figures. The author reviewed, edited and approved all text and takes full responsibility for the content.

\bibliographystyle{unsrt}
\bibliography{reference}

\end{document}